\documentclass[10pt,twocolumn,letterpaper]{article}

\usepackage[pagenumbers]{cvpr} 

\newcommand{\TODO}[1]{\textbf{\color{red}[TODO: #1]}}
\renewcommand{\TODO}[1]{}

\usepackage{amsmath,amssymb,amsthm}
\usepackage{booktabs}
\usepackage{multirow}
\usepackage{capt-of}
\usepackage{xspace}
\usepackage{tikz}
\usetikzlibrary{positioning,arrows.meta,fit,calc}
\newtheorem{proposition}{Proposition}
\newcommand{\Rimg}{\ensuremath{R_{\mathrm{img}}}\xspace}
\newcommand{\Rref}{\ensuremath{R_{\mathrm{ref}}}\xspace}
\newcommand{\Jimg}{\ensuremath{J_{\mathrm{img}}}\xspace}
\newcommand{\Jref}{\ensuremath{J_{\mathrm{ref}}}\xspace}

\definecolor{prrblue}{HTML}{2A78D6}
\definecolor{wmorange}{HTML}{E07A2F}
\definecolor{closedgray}{HTML}{8A8984}

\definecolor{cvprblue}{rgb}{0.21,0.49,0.74}
\usepackage[pagebackref,breaklinks,colorlinks,allcolors=cvprblue]{hyperref}

\def\confName{CVPR}
\def\confYear{2027}

\title{Native Evasion Is Not Removal: Recovery-Aware Evaluation and\\Pathway-Restricted Regeneration for Latent Watermarks}

\author{Hon Ming Yam$^{1}$ \quad Chun Pong Lau$^{1}$\\
$^{1}$City University of Hong Kong \quad 
{\tt\small \{hmyam4, cplau27\}@cityu.edu.hk}
}

\begin{document}
\twocolumn[{%
\renewcommand\twocolumn[1][]{#1}%
\maketitle
\begin{center}
  \includegraphics[width=\textwidth]{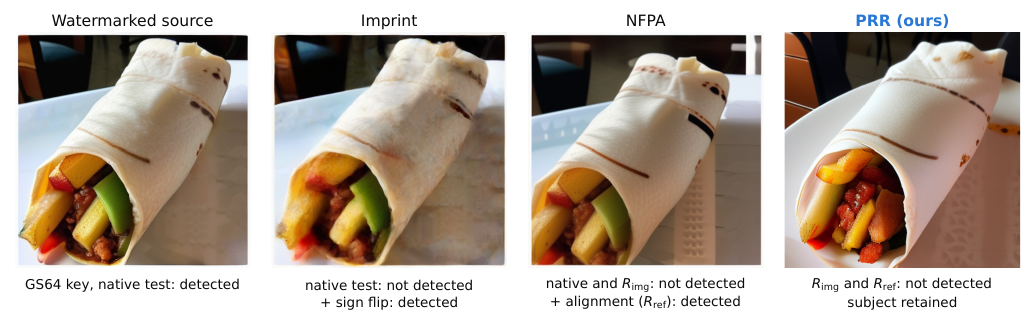}
  \captionof{figure}{One Gaussian Shading (GS64) source and three attacks.
  Imprint and the Next Frame Prediction Attack (NFPA) both evade the
  provider's native test. Flipping the sign of the estimated noise finds the
  watermark in the Imprint output from that image alone; reference-assisted
  alignment to the source finds it in the NFPA output. Our pathway-restricted
  regeneration (PRR) keeps the main subject and is detected by neither test
  set. Outcomes use the shared calibrated cutoffs of \cref{sec:eval}; the
  example is the first GS64 source, in a fixed identifier order, showing all
  three outcomes.}
  \label{fig:teaser}
\end{center}
\vspace{0.5em}
}]
\begin{abstract}
Diffusion models can hide a watermark in the random noise from which an image
is generated. Attacks that try to remove it are usually judged by one
question: does the provider's standard detector still find it? We show that
this overstates removal. A verifier can re-run its test in a few cheap ways:
invert the image with another number of steps, test the sign-flipped noise,
recompress the image, or, in a reference-assisted setting that still holds
the original image, align the two first. On 128 Stable Diffusion XL images,
these tests find the watermark again in 41 of the 127 images that Imprint
appeared to clean, using the attacked image alone, and alignment finds it in
106 of the 128 images cleaned by the Next Frame Prediction Attack (NFPA). To
see what lets an attack evade these tests, we trace each route by which
information from the original reaches the attacked image, and limit how much
each route can carry. If the noisy starting image keeps almost nothing, the
image-only tests miss the watermark in 99.8\% of outputs, but the
subject survives in only 7.6\%. Our pathway-restricted regeneration (PRR)
therefore splits the two jobs: it starts from fresh noise, which carries no
watermark, and passes content only through DINOv2 features, which describe
what the image shows. A data-processing bound limits what an image-only
verifier can find to what those features carry. At detection thresholds set
on clean images, PRR keeps the main subject and passes every test on 98.6\%
of 1,024 outputs across four Gaussian Shading and Tree-Ring settings, more
than every compared attack.
\end{abstract}

\section{Introduction}
\label{sec:intro}

Diffusion models~\cite{ho2020ddpm,rombach2022ldm} generate an image by
gradually denoising random noise.
Latent-noise watermarks hide a secret pattern, set by a key, in that starting
noise. Tree-Ring places the pattern in the Fourier spectrum of the
noise~\cite{wen2023treering}, and Gaussian Shading encodes an encrypted
message in it~\cite{yang2024gaussianshading}. To check an image, the provider
runs the model backwards (inversion) to estimate the starting noise and tests
the estimate against the key. Removal attacks aim to fail this test. Some
regenerate the image: they add noise and denoise it again~\cite{zhao2024provably},
or redraw it from fresh noise guided by features of the
original~\cite{liu2025ctrlregen}. Others push the estimated noise away from
the watermark, as SingleImage (SI)~\cite{jain2025singleimage} and
MarkNull~\cite{cao2026marknull} do, imprint another noise through a stand-in
model (Imprint~\cite{muller2025imprint}), or replace the image by a predicted
next video frame (the Next Frame Prediction Attack, NFPA~\cite{qiu2025nfpa}).

These attacks are judged by whether the provider's standard (native) test
still fires. A suspicious verifier can try more. It can invert with another
number of steps, test the sign-flipped noise, recompress the image first, or,
if it can look up the original image, align the attacked image to it. We fix
such a set of recovery tests and ask whether an attack still evades them. Two
verifiers differ in what they hold: \Rimg sees only the attacked image, and
\Rref, the reference-assisted verifier, also has the original for alignment
(\cref{fig:teaser}).

Often the attack does not survive. On 128 Stable Diffusion XL
(SDXL)~\cite{podell2024sdxl} images, Imprint evades the native test on 127.
Flipping the sign of the estimated noise finds the watermark again in 38 of
them, and all \Rimg tests in 41. Imprint pushes the estimated noise toward
the negative of the watermark~\cite{muller2025imprint}, which fools a test
that looks in one direction but not one that looks in both. NFPA evades every
\Rimg test on all 128 images, but alignment finds the watermark in 106: NFPA
mostly shifts the image, and alignment undoes the shift. The same tests also
catch 12--20\% of the evasions of three further attacks in five settings
(\cref{sec:exp-recovery}). Passing the native test is therefore not removal,
and two cheap tests, sign flipping and alignment, belong in verification.

What lets an attack evade these tests? A test can only find watermark
information that reaches the attacked image along some route, or pathway,
from the original. Regeneration has two kinds: the noisy original that the
generator starts from (the latent pathway), and signals computed from the
original that guide it (conditioning pathways). Existing regeneration leaves
a pathway open: noising-and-denoising starts from the noisy original, and
CtrlRegen also passes edge maps of the original, so \Rimg detects
50.5--89.4\% of their outputs (\cref{tab:main}). We therefore limit how much
each pathway can carry. Adding noise acts as a noisy channel, and an
information budget $b$ caps how much the noisy start still tells about the
original; we call regeneration under this cap Pure IG, after the information
geometry~\cite{amari2016information} of the channel. Tighter budgets mean fewer detections: \Rimg
non-recovery, the share of outputs that no test detects, rises from 10.6\%
at 1.62 nats (natural-log information units) per coordinate to 99.8\% at
$b=0.03$ (\cref{fig:capacity}). But
the same pathway carries the content, and Pure IG keeps the subject in only
7.6\% of outputs. The two jobs therefore need different pathways.
Pathway-restricted regeneration (PRR) sets $b=0$, starting from fresh noise
that carries nothing from the original, and passes content only through
DINOv2 features~\cite{oquab2024dinov2}, which describe objects and scenes. A
data-processing bound then limits what an image-only verifier can find to
what these features carry (\cref{prop:dpi}).

We score every output jointly, requiring retention and non-detection at
cutoffs shared by all methods. Across four
Gaussian Shading and Tree-Ring configurations on 128 prompt clusters, PRR
succeeds jointly on 99.0\% of outputs under \Rimg and 98.6\% under \Rref,
more than each of the eight other attack configurations run on all clusters.

Our contributions are:
\begin{itemize}
\item \textbf{Current removal is fragile.} A fixed recovery test set
  separates attacked-image-only from reference-assisted verification, with
  cutoffs calibrated on clean images. It shows that native evasion overstates
  removal for Imprint and NFPA, for reasons that follow from their designs.
\item \textbf{An information-budget principle.} Each source pathway of a
  regeneration attack is bounded by the information it can carry. On the
  latent pathway the budget trades recovery against retention across
  generators, and opening a spatial pathway halves joint success, as the
  principle predicts.
\item \textbf{PRR, the principle's $b=0$ instance.} PRR closes the latent
  pathway and keeps one semantic pathway, with a conditional data-processing
  bound for image-only verifiers. On the four Gaussian Shading and Tree-Ring
  configurations it has the highest joint success of all compared attacks
  under both regimes and at every tested cutoff. It needs no surrogate of the
  target model and no knowledge of the scheme, and takes 1.88~s per output,
  over 500 times less than Imprint and SI.
\end{itemize}

\section{Related Work}
\label{sec:related}

\paragraph{Latent-noise watermarks.}
Tree-Ring embeds a key in the Fourier spectrum of the initial
latent~\cite{wen2023treering}. RingID traces part of Tree-Ring's robustness to
a distribution shift and extends it to many keys~\cite{ci2024ringid}. Gaussian
Shading maps an encrypted payload to latent samples and preserves the latent
distribution~\cite{yang2024gaussianshading}, and the PRC watermark selects
latents with a pseudorandom code~\cite{gunn2025undetectable}. Later schemes
add group identifiers to the noise~\cite{arabi2025hidden}, embed the mark
during generation~\cite{huang2024robin}, or optimize the latent of an existing
image~\cite{zhang2024zodiac}. All verify
by inverting the image, usually with denoising diffusion implicit model (DDIM) inversion~\cite{song2021ddim}; exact inversion
improves discrimination~\cite{hong2024exact}. We study latent-noise
schemes, not post-hoc or decoder-based ones such as
HiDDeN~\cite{zhu2018hidden}, StegaStamp~\cite{tancik2020stegastamp} and Stable
Signature~\cite{fernandez2023stable}, because our tests vary the inversion.

\paragraph{Removal attacks and their gaps.}
Noising-and-denoising regeneration~\cite{zhao2024provably}, with a matching
account for diffusion purification~\cite{saberi2024robustness}, keeps the
noised source latent, which still carries the watermark: at noise steps 60 to
500 it keeps the subject in at least 96\% of outputs, yet 60.3--89.4\% of them are
detected under \Rimg (\cref{tab:main}). CtrlRegen regenerates from fresh noise
under DINOv2 and Canny control~\cite{liu2025ctrlregen}; the Canny edges are a
spatial pathway from the source, and about half of its outputs are detected
(\cref{tab:main,tab:ablation}). Optimization-based attacks perturb the image against a
surrogate of the watermark or the detector~\cite{jiang2023evading}, using
surrogate keys~\cite{lukas2024leveraging}, a
single watermarked image~\cite{jain2025singleimage}, on-manifold latent
edits~\cite{cao2026marknull} or spectral disruption~\cite{kassis2025unmarker}.
In our setting, public proxies against an SDXL target at $512\times512$, SI
and MarkNull evade the native test on 25 and 55 of 128 outputs
(\cref{tab:common}). Imprinting~\cite{muller2025imprint} drives the estimated
noise toward the negative of the watermark, which a sign-flipped test detects, and
NFPA~\cite{qiu2025nfpa} shifts the image, which alignment undoes (\cref{tab:common}). These works and benchmarks such as
WAVES~\cite{an2024waves} score removal with the native detector alone, so
gaps that depend on recovery do not appear in their evaluations. We keep the attacks unchanged and vary the verifier.

\paragraph{Recovery and provenance.}
Alignment is the classic defense against geometric
attacks on watermarks~\cite{oruanaidh1998rotation,pereira2000template}.
Concurrent preprints ask whether removal leaves forensic traces that a
key-free detector finds~\cite{goonatilake2026forensic}, and argue that
regeneration removes post-hoc watermarks because payload information
vanishes~\cite{guo2026vanishing}. Our verifier holds the key and re-tests the
latent-noise watermark itself.

\paragraph{Conditioning pathways.}
CtrlRegen combines image-prompt adapters~\cite{ye2023ipadapter}, ControlNet
edges~\cite{zhang2023controlnet} and DINOv2 features~\cite{oquab2024dinov2} for
fidelity~\cite{liu2025ctrlregen}. Our principle instead chooses pathways by
the watermark information each can transmit, and it predicts that the Canny
pathway costs recovery (\cref{sec:exp-ablation}).

\section{Recovery-Aware Evaluation}
\label{sec:eval}

\paragraph{Threat model.}
A provider generates an image with a latent-noise watermark under a secret key
and later verifies suspect images with the key and its own model. The attacker
receives one watermarked image $x$ and releases an image $y$. It has no access
to the detector, the key, the target model's weights, or the prompt and seed
of $x$, and it may use public models. The attack succeeds on $x$ when $y$
keeps the main subject and core scene of $x$ and the verifier does not detect
the watermark in $y$.

\paragraph{Recovery regimes.}
The verifier inverts an image with the target model and tests the estimated
initial noise against the key. Instead of one test, it applies the fixed set
of \cref{tab:suite}. \Rimg uses only the released image: the image as
released or after JPEG at quality 90, inversion with 25 or 50 DDIM steps, and
the estimated noise or its sign-flipped copy, for 8 tests. \Rref, the
reference-assisted regime, adds the same 8 tests after aligning $y$ to the
source $x$ by phase correlation~\cite{kuglin1975phase}, a standard estimate of the shift between two
images that does not use the key. \Rref assumes that the provider can
retrieve the exact source, for example from its generation log. Alignment
only moves the image and the keyed test supplies the evidence, so \Rref does
not cover attribution by content retrieval. Because \Rref assumes more, we report
the two regimes separately and never pool them.

\begin{table}[t]
\centering
\small
\setlength{\tabcolsep}{3pt}
\begin{tabular}{@{}llcc@{}}
\toprule
Test added & Undoes & \Rimg & \Rref \\
\midrule
50-step inversion & -- (native test) & \checkmark & \checkmark \\
Sign-flipped noise & sign flip of the pattern & \checkmark & \checkmark \\
JPEG-90 before inversion & fragile perturbation & \checkmark & \checkmark \\
25-step inversion & step-specific error & \checkmark & \checkmark \\
Alignment to the source & shift of the image & & \checkmark \\
\midrule
Tests in total & & 8 & 16 \\
\bottomrule
\end{tabular}
\caption{Recovery tests. \Rimg crosses two image formats (as released,
JPEG-90), two inversion lengths (50, 25 steps) and two signs, for 8 tests;
\Rref adds the same 8 on the image aligned to the source. The native test is
the first row alone. Undoes: the evasion each test counters.
\Cref{tab:common} adds the rows in this order.}
\label{tab:suite}
\end{table}

\paragraph{Detection and calibration.}
Each test gives a log-evidence $-\log p$, where $p$ is the $p$-value of the
watermark test, so larger values mean stronger evidence of the watermark; an output is detected under a regime when the maximum
evidence over the regime's tests exceeds a cutoff. Many tests per image
inflate false positives at the usual per-test levels (supplementary
material), so we calibrate on clean images. Each clean source
in a calibration split passes through each of the 12 calibrated attack
configurations at two seeds plus an unmodified identity endpoint, 25
endpoints in total, and every output
is scored against every key. A prompt cluster, a prompt with its near-duplicates, contributes its maximum evidence
over all endpoints. Within each of the two prompt corpora, the cutoff is the
largest of 128 cluster maxima, and the shared cutoff for each watermark and
regime is the larger of the two corpus cutoffs. The cutoffs range from 9.6
(ring-pattern Tree-Ring) to 15.4 (RingID) and apply to every method. Under exchangeability
within a corpus, a new clean cluster exceeds its corpus cutoff with marginal
probability at most $1/129$ (0.78\%)~\cite{angelopoulos2023conformal}. On 64 further clusters per corpus,
disjoint from calibration, at most 2 of 128 exceed the cutoffs for any
watermark and regime (one-sided 95\% Clopper--Pearson upper
bounds~\cite{clopper1934use} 5.6--8.2\%). SI and Imprint
take about 20 GPU minutes per image, so their clean outputs are not part of
the calibration; they are scored at the same cutoffs.

\paragraph{Outcomes.}
For each output we record native non-detection (the single native test of
\cref{tab:suite}, scored at the calibrated \Rimg cutoff), non-recovery (no
test of the regime detects it) under \Rimg and \Rref, and subject retention. Two blinded automated review passes judge, pair
by pair, whether the main subject and core scene of the source are retained
in the output; texture, color and small layout changes are allowed. An output
counts as retained only when both passes say so. Joint success under a regime
(\Jimg, \Jref) requires retention and non-recovery on the same output; we never
multiply marginal rates. Detection is not recovery of the payload, and
non-recovery is not erasure of the watermark.

\section{Information Pathways and PRR}
\label{sec:method}

\begin{figure*}[t]
\centering
\begin{minipage}[b]{0.635\textwidth}
\centering
\includegraphics[width=\linewidth]{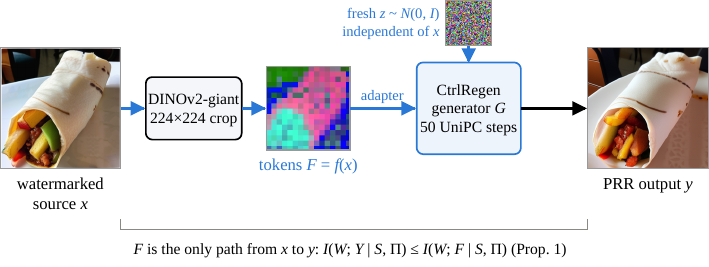}
\\[1pt]{\scriptsize (a)}
\end{minipage}%
\hfill
\begin{minipage}[b]{0.345\textwidth}
\centering
\footnotesize
\setlength{\tabcolsep}{2.5pt}
\begin{tabular}{@{}lcccc@{}}
\toprule
Attack & Latent $C$ & Sem. & Spat. & Color \\
\midrule
Zhao $t{=}60$ & 1.62 & -- & -- & -- \\
Zhao $t{=}200$ & 0.87 & -- & -- & -- \\
Zhao $t{=}500$ & 0.23 & -- & -- & -- \\
Pure IG & 0.03 & -- & -- & -- \\
CtrlRegen$^\ddagger$ & 0 & DINO & Canny & -- \\
Caption-only & 0 & caption & -- & -- \\
DINO-off & 0 & -- & -- & -- \\
\textbf{PRR (ours)} & \textbf{0} & \textbf{DINO} & -- & -- \\
\bottomrule
\end{tabular}
\\[4pt]{\scriptsize (b)}
\end{minipage}
\caption{PRR and the pathways of regeneration attacks. (a) PRR on the
source of \cref{fig:teaser}. The source $x$ reaches the generator only through
its DINOv2 patch tokens $F=f(x)$, shown by their first three principal
components and injected through an image-prompt adapter; generation starts
from a Gaussian latent drawn independently of $x$. Because $F$ is the only
path from $x$ to $y$, a verifier that tests only $y$ (\Rimg) can detect no
more than $F$ carries. (b) Pathways opened by each
regeneration attack. Latent $C$ is the capacity of \cref{eq:capacity} in nats
per latent coordinate ($\hat v=1.53$), with 0 when the initial latent is
independent of $x$; -- marks a closed pathway. Zhao: noising to step $t$
and denoising; DINO-off: PRR with DINO scale 0; caption-only: a caption of
$x$ replaces DINO. Spatial control uses Canny
edges of $x$; color is CtrlRegen's color transfer from $x$ applied after
generation. $^\ddagger$The configuration of \cref{tab:main}, without color
transfer.}
\label{fig:pipeline}
\end{figure*}

\subsection{Pathways in regeneration}
A regeneration attack produces $y=G(z,c(x))$, where $z$ is the initial latent
and $c(x)$ collects the conditioning signals computed from the source $x$
(\cref{fig:pipeline}). The watermark reaches $y$ through the latent pathway
when $z$ depends on $x$, as in partial noising, and through a conditioning
pathway when $c(x)$ does. A recovery test can only find what a pathway
transmitted. Our principle is to bound the information each pathway carries
about the source, and to spend that budget only where it serves the content.
\Cref{sec:budget,sec:transmit} bound the two kinds of pathway, and
\cref{sec:prr} derives PRR from the bounds.

\subsection{Information budget on the latent pathway}
\label{sec:budget}
Partial noising passes the encoded source $z_0$ through the Gaussian channel
$z_t=\sqrt{\bar\alpha_t}\,z_0+\sqrt{1-\bar\alpha_t}\,\epsilon$. Its
Fisher information about $z_0$ is $\bar\alpha_t/(1-\bar\alpha_t)$ per
coordinate, so a shift $\delta$ of $z_0$ moves $z_t$ by a Kullback--Leibler
(KL) divergence of
$\tfrac12\,\bar\alpha_t\lVert\delta\rVert^2/(1-\bar\alpha_t)$, its squared
Fisher length. Under a Gaussian reference model with per-coordinate variance
$\hat v$, the channel's capacity is
\begin{equation}
  C(t)=\tfrac12\log\bigl(1+\hat v\,\bar\alpha_t/(1-\bar\alpha_t)\bigr)
  \quad\text{nats per coordinate.}
  \label{eq:capacity}
\end{equation}
$C(t)$ bounds what the noised latent can carry about the source, watermark
included; it is a property of the channel, not an estimate of the watermark's
mutual information. The information-budget rule starts generation at the
first timestep with $C(t)\le b$; we call regeneration under this rule Pure IG
(information geometry): the channel's Fisher signal-to-noise ratio sets its
geometry and its mutual-information capacity sets the budget. With $\hat v=1.53$, estimated on public
reference latents, $b=0.03$ selects $t=795$ ($\bar\alpha_t=0.039$,
$C=0.0297$). Noising-and-denoising at steps 60,
200 and 500 corresponds to $C=1.62$, 0.87 and 0.23.

\begin{figure}[t]
\centering
\includegraphics[width=\columnwidth]{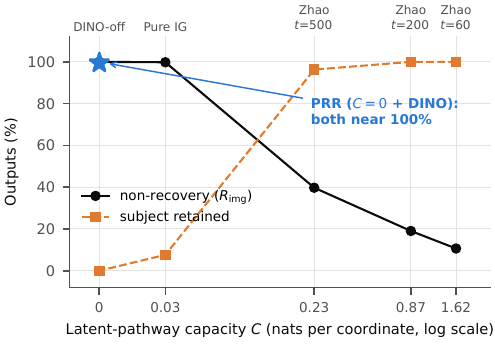}
\caption{The information budget on the latent pathway. \Rimg non-recovery
(black) and subject retention (orange) over all 128 prompt clusters (1,024
outputs per attack) against the capacity $C$ of \cref{eq:capacity}. Attacks
that keep only the latent pathway trade one for the other; PRR (blue) closes
the latent pathway ($C=0$) and restores content through DINO features. The
points use different generators (Zhao and Pure IG: Stable Diffusion 2.1;
DINO-off and PRR: CtrlRegen), so the curve shows the trend, not a single
sweep.}
\label{fig:capacity}
\end{figure}

\Cref{fig:capacity} shows the effect of the budget. As $C$ falls, \Rimg
non-recovery rises from 10.6\% to 99.8\%: at $b=0.03$ almost no output is
detected by the tested recovery procedures. Subject retention follows the opposite course
and drops to 7.6\%: the source information that carries the watermark also
carries the content. None of the tested budgets on the latent pathway alone
gives both, so content must come through another pathway.

\subsection{What a conditioning pathway can transmit}
\label{sec:transmit}
Consider a regeneration that closes the latent pathway, so that the source
reaches the generator only through features $F=f(X)$. Let $W\in\{0,1\}$ indicate whether $x$ is watermarked and $S$ be the
verifier's side information: the key for Tree-Ring, and the key, nonce and
payload for Gaussian Shading. Let $\Pi$ collect the prompt and other fixed
conditions, with $W\perp(S,\Pi)$. The attack produces $Y=G(F,\Pi,U)$ with
fresh randomness $U$; we assume no other source-dependent input bypasses $F$.

\begin{proposition}[Conditional data processing]
\label{prop:dpi}
$I(W;Y\mid S,\Pi)\le I(W;F\mid S,\Pi)$. Let a verifier see only $Y$ and $S$, and
let $\alpha$ and $\beta$ be its acceptance rates on regenerated clean and
regenerated watermarked images at fixed $(s,\pi)$. With $D$ the KL divergence
between the two feature distributions at $(s,\pi)$,
\begin{equation}
  \lvert\beta-\alpha\rvert\le\min\bigl\{\sqrt{D/2},\ \sqrt{1-e^{-D}}\bigr\}.
  \label{eq:gap}
\end{equation}
\end{proposition}

The proof, in the supplementary material, chains the data-processing
inequality for relative entropy with Pinsker's and the Bretagnolle--Huber
inequalities~\cite{canonne2022short}. The bound concerns the advantage over
regenerated clean images, so $\alpha$ must be measured under the same
regeneration. It covers \Rimg; under \Rref the verifier also uses $x$ and the
bound does not apply. In words, if adding the watermark barely changes the
features, testing $y$ barely helps the verifier. The bound is small when $f$ is nearly invariant to
the watermark, and a semantic encoder should be: a latent-noise watermark is
a keyed pattern in the initial noise, not a property of the objects or scene,
which is what DINOv2 is trained to represent. We do not estimate $D$, but two
lower-bound checks find little (supplementary material): a key-free probe on
$F$ is near chance (area under the curve 0.48--0.57), and on Gaussian Shading
and Tree-Ring, PRR outputs are accepted under their true identity $S$ at most
3.1 percentage points (pp) more often than under wrong identities.

\subsection{Pathway-restricted regeneration}
\label{sec:prr}
The two bounds give PRR. \Cref{sec:budget} shows that the latent pathway
cannot carry content without carrying the watermark, so PRR sets $b=0$;
\cref{prop:dpi} bounds what one conditioning pathway can pass, so PRR keeps
exactly one, a semantic pathway (\cref{fig:pipeline}):
\begin{enumerate*}[label=(\roman*)]
\item the initial latent $z\sim\mathcal{N}(0,I)$ is drawn independently of
  $x$, and $x$ is never encoded by the generator's variational autoencoder (VAE);
\item $c(x)=f(x)$ is the penultimate-layer token sequence of DINOv2-giant on
  $x$ resized and center-cropped to $224\times224$, injected through an
  image-prompt adapter~\cite{ye2023ipadapter} at scale 1;
\item no spatial or color pathway is opened: spatial control receives a fixed
  neutral image, and the output's colors are not matched to $x$.
\end{enumerate*}
We instantiate $G$ with the public CtrlRegen
components~\cite{liu2025ctrlregen}, run with 50 steps of the unified
predictor--corrector (UniPC) sampler~\cite{zhao2023unipc}, guidance scale 2 and a fixed generic text
prompt. CtrlRegen also opens Canny and color pathways. The principle
predicts that each adds recovery in proportion to the source information it
carries: much for Canny edges, a pixel-aligned map of $x$, little for color
transfer, a few global statistics (\cref{sec:exp-ablation}).

\section{Experiments}
\label{sec:exp}

\subsection{Setup}
\label{sec:exp-setup}

\paragraph{Sources and watermarks.}
The target model is SDXL base without the refiner, run at $512\times512$
with 50 DDIM steps and classifier-free guidance~\cite{ho2022cfg} at scale 7.5. This non-native resolution bounds
compute and matches the public Stable Diffusion 1.5 and 2.1 proxies of the
attacks, so their latents align with the target's.
We sample 128 prompt clusters, 64 from COCO captions~\cite{lin2014coco} and 64
from DiffusionDB~\cite{wang2023diffusiondb}. Each prompt is generated under
four watermark configurations, each with its own key and, for Gaussian
Shading, its own payload: Gaussian Shading with channel copy 1 and spatial
copy 8 (GS64) or 4 (GS16), and Tree-Ring with a ring pattern of radius 10 in
channel 3 (TR-ring) or a random pattern of radius 12 in channel 1 (TR-rand).
This gives 512 sources. A common subset of 32 clusters (128 sources) serves
the two slow attacks. RingID~\cite{ci2024ringid} adds one source per cluster
(128 sources, 32 in the common subset) with the official embedding; we detect
it with our Tree-Ring test applied jointly to both watermark channels instead
of the official L1 distance, and report it separately from the four main
configurations.

\paragraph{Attacks.}
Every attack sees one RGB image and public models only.
SI~\cite{jain2025singleimage} runs its 15,000 updates and
Imprint~\cite{muller2025imprint} its 151 updates with 50 proxy steps, both on a
Stable Diffusion 2.1 proxy at seed 0 on the common subset. NFPA uses the same
proxy with 10 steps and cross-frame attention, and MarkNull~\cite{cao2026marknull}
a Stable Diffusion 1.5 proxy. Pure IG uses $b=0.03$ on the Stable Diffusion
2.1 proxy. CtrlRegen uses DINO and Canny control and, like PRR, no color
matching. Caption-only regeneration uses PRR's generator and initial latents
but conditions on a LLaVA-1.5~\cite{liu2024llava15} caption of the attacked
image instead of DINO features. Noising-and-denoising regeneration
(Zhao)~\cite{zhao2024provably} uses Stable Diffusion 2.1 at noise steps 60,
200 and 500. All other attacks run at seeds 0 and 1 on all 512 sources and on
the 128 RingID sources. A DINO-off arm shares PRR's backend, sources and
initial latents and sets the DINO scale to 0. All settings, including PRR's
adapter scale and the budget $b$, were fixed on development images whose
prompts appear in no evaluation, calibration or audit split. Cutoffs use only
the calibration split, and audit clusters were scored after the cutoffs were
fixed. No detector score guided a setting, a seed or stopping, and every
generated output is reported.

\paragraph{Evaluation.}
Detection uses DDIM inversion~\cite{song2021ddim} with the target model and
the tests of \cref{sec:eval}. Subject labels come from three sets of
automated reviews (supplementary material); every interval and test takes
both arms from one set. We also report the learned perceptual image patch similarity (LPIPS,
$\downarrow$)~\cite{zhang2018lpips} and the cosine similarity of Contrastive Language--Image
Pre-training (CLIP) ViT-L/14 image embeddings of source and output ($\uparrow$)~\cite{radford2021clip}.
The prompt cluster is the sampling unit. Intervals are 95\% intervals from
10,000 bootstrap~\cite{efron1979bootstrap} resamples of clusters, stratified by corpus, with
watermark variants and seeds kept together. $P$-values come from a paired cluster
randomization test (exact on the common subset), and Holm's
method~\cite{holm1979simple} adjusts 18 joint-success contrasts together:
PRR against each attack of \cref{tab:main} and against Imprint, under both
regimes.

\subsection{Native evasion is often re-detected}
\label{sec:exp-recovery}

\begin{table}[t]
\centering
\footnotesize
\setlength{\tabcolsep}{1.3pt}
\begin{tabular}{@{}lrrrrrrrrr@{}}
\toprule
& \multicolumn{2}{c}{Not det.$\uparrow$} & \multicolumn{2}{c}{Non-rec.$\uparrow$} & & \multicolumn{2}{c}{Joint$\uparrow$} & & \\
\cmidrule(lr){2-3}\cmidrule(lr){4-5}\cmidrule(lr){7-8}
Attack & Nat. & +Sign & \Rimg & \Rref & Subj.$\uparrow$ & \Jimg & \Jref & LPIPS$\downarrow$ & CLIP$\uparrow$ \\
\midrule
SI$^\dagger$       &  25 &  25 &  21 &  21 & 128 &  21 &  21 & .260 & .895 \\
Imprint$^\dagger$  & 127 &  89 &  86 &  85 & 128 &  86 &  85 & .165 & .896 \\
NFPA               & 128 & 128 & 128 &  22 & 124 & 124 &  22 & .607 & .900 \\
MarkNull           &  55 &  55 &  44 &  44 & 128 &  44 &  44 & .051 & .941 \\
Zhao $t{=}60$      &  17 &  17 &  16 &  16 & 128 &  16 &  16 & .050 & .958 \\
Zhao $t{=}200$     &  34 &  34 &  25 &  25 & 128 &  25 &  25 & .096 & .943 \\
Zhao $t{=}500$     &  66 &  66 &  50 &  46 & 125 &  48 &  44 & .254 & .862 \\
CtrlRegen$^\ddagger$ &  66 &  66 &  59 &  58 & 128 &  59 &  58 & .292 & .902 \\
\midrule
Caption-only      & 128 & 128 & 128 & 128 &  32 &  32 &  32 & .801 & .620 \\
Pure IG            & 128 & 128 & 128 & 128 &  14 &  14 &  14 & .602 & .611 \\
\midrule
PRR (ours)         & 126 & 126 & 125 & 125 & 128 & \textbf{125} & \textbf{125} & .475 & .867 \\
\bottomrule
\end{tabular}
\caption{Common subset: 128 outputs per attack (32 prompt clusters $\times$ 4
watermarks, seed 0), counts at the shared calibrated cutoffs. Not detected (Not det.) and
non-recovery (Non-rec.) add tests cumulatively: the native test (Nat., the provider's
single test of \cref{tab:suite} at the \Rimg cutoff), then the sign flip, then
all tests on the released image (\Rimg), then reference-assisted alignment
(\Rref).
Arrows give the better direction for the attack; LPIPS and CLIP measure
closeness to the source. Subj.\ counts outputs whose subject both review
passes retain; \Jimg and \Jref count outputs that are retained and not
detected under the regime. Bold marks the highest joint count.
Caption-only and Pure IG are our controls.
$^\dagger$Clean outputs of SI and Imprint are not part of the calibration
(\cref{sec:eval}). $^\ddagger$Without color transfer (full configuration in
\cref{tab:ablation}).}
\label{tab:common}
\end{table}

\Cref{tab:common} separates native evasion from non-recovery. Imprint evades
the native test on 127 of 128 outputs; the sign flip alone re-detects 38 of
them, the remaining \Rimg tests 3 more, and alignment one more. Before the
sign flip, its Gaussian Shading outputs decode with mean bit accuracies of
0.34 (GS64) and 0.41 (GS16), below the 0.5 of an unrelated image, as its
objective predicts. NFPA evades on
all 128 outputs and stays undetected under every \Rimg test; alignment
re-detects 106 (both breakdowns in the supplementary material). NFPA's own clean outputs are part of the calibration, so the collapse is not
explained by clean images exceeding the cutoff.

The tests are not specific to these two attacks. For MarkNull, CtrlRegen and
Zhao regeneration, the sign flip re-detects nothing, but recompression and
the other inversion length re-detect 12--20\% of native evasions over all
128 clusters (\eg, 100 of 507 for Zhao at $t=500$).

\subsection{Retention and resistance}
\label{sec:exp-retention}

\begin{table*}[t]
\centering
\small
\setlength{\tabcolsep}{4.2pt}
\begin{tabular}{@{}lrrrrrrrrrrr@{}}
\toprule
& \multicolumn{2}{c}{Non-rec.$\uparrow$} & & \multicolumn{2}{c}{Joint$\uparrow$} & \multicolumn{2}{c}{PRR minus attack (pp)} & \multicolumn{2}{c}{RingID joint$\uparrow$} & & \\
\cmidrule(lr){2-3}\cmidrule(lr){5-6}\cmidrule(lr){7-8}\cmidrule(lr){9-10}
Attack & \Rimg & \Rref & Subj.$\uparrow$ & \Jimg & \Jref & \Jimg & \Jref & \Jimg & \Jref & LPIPS$\downarrow$ & CLIP$\uparrow$ \\
\midrule
NFPA            & 100.0 & 17.0 & 93.6 & 93.6 & 15.9 & $+5.5^{*}$ [3.3, 7.7] & $+82.7^{*}$ [80.2, 85.3] & \textbf{98.0} & 0.4 & .596 & .891 \\
MarkNull        & 33.0 & 33.0 & 100.0 & 33.0 & 33.0 & $+66.0^{*}$ [63.2, 68.8] & $+65.6^{*}$ [62.8, 68.5] & 0.0 & 0.0 & .058 & .940 \\
Zhao $t{=}60^\S$   & 10.6 & 10.6 & 100.0 & 10.6 & 10.6 & $+88.2^{*}$ [86.0, 90.3] & $+87.8^{*}$ [85.6, 89.9] & 0.0 & 0.0 & .055 & .959 \\
Zhao $t{=}200^\S$  & 19.0 & 19.0 & 100.0 & 19.0 & 19.0 & $+79.8^{*}$ [77.6, 81.9] & $+79.4^{*}$ [77.1, 81.5] & 0.8 & 0.8 & .103 & .943 \\
Zhao $t{=}500^\S$  & 39.7 & 37.7 & 96.3 & 38.1 & 36.3 & $+60.7^{*}$ [58.0, 63.6] & $+62.1^{*}$ [59.4, 64.7] & 3.9 & 2.3 & .264 & .864 \\
CtrlRegen$^\ddagger$ & 49.5 & 49.1 & 100.0 & 49.5 & 49.1 & $+49.5^{*}$ [46.7, 52.2] & $+49.5^{*}$ [46.9, 52.1] & 7.0 & 6.6 & .292 & .907 \\
\midrule
Caption-only$^\S$ & 100.0 & 100.0 & 34.1 & 34.1 & 34.1 & $+64.7^{*}$ [60.4, 68.9] & $+64.4^{*}$ [60.1, 68.5] & 29.3 & 29.3 & .800 & .636 \\
Pure IG         & 99.8 & 99.7 & 7.6 & 7.6 & 7.6 & $+91.4^{*}$ [89.2, 93.7] & $+91.0^{*}$ [88.7, 93.2] & 17.6 & 16.8 & .610 & .596 \\
\midrule
PRR (ours)      & 99.3 & 98.9 & 99.7 & \textbf{99.0} & \textbf{98.6} & -- & -- & 73.0 & \textbf{70.3} & .471 & .868 \\
\bottomrule
\end{tabular}
\caption{All 128 prompt clusters: 1,024 outputs per attack on the four main
watermarks (512 sources $\times$ 2 seeds) and 256 on RingID, percentages at
the shared calibrated cutoffs. \Rimg tests the released image alone; \Rref
(reference-assisted) also aligns it to the source. Non-rec.: no test of the
regime detects the output; Subj.: subject retained by both review passes;
Joint: both. Arrows: better direction for the attack; LPIPS and CLIP measure
closeness to the source. PRR minus attack: paired joint-success difference
with its 95\% cluster bootstrap interval; $^{*}$Holm-adjusted $p<0.01$ over
18 contrasts (PRR against each attack and Imprint, both regimes).
$^\S$Second review set, under which PRR scores 99.5 / 98.8 / 98.4 (Subj.,
\Jimg, \Jref). Caption-only and Pure IG are our controls. Bold: highest joint
success per column. $^\ddagger$Without color transfer (\cref{tab:ablation}).
SI and Imprint, run on the common subset only, are in \cref{tab:common}.}
\label{tab:main}
\end{table*}

\begin{figure}[t]
\centering
\includegraphics[width=\columnwidth]{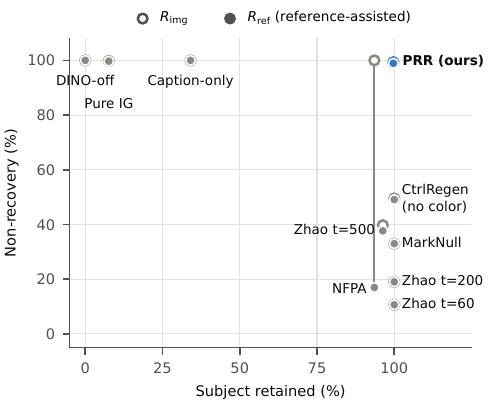}
\caption{Subject retention against non-recovery (no test of the regime
detects the output), all 128 prompt clusters (1,024 outputs per attack), at
the shared calibrated cutoffs. Hollow: \Rimg, the released image alone;
filled: \Rref, reference-assisted alignment. DINO-off, caption-only and Pure IG are our
controls; caption-only and Zhao use a second automated review set; CtrlRegen
is without color transfer.}
\label{fig:tradeoff}
\end{figure}

PRR combines what the other attacks offer separately: on all 128 clusters its
joint success exceeds every other attack under both regimes (\cref{tab:main},
\cref{fig:tradeoff}). Against NFPA, PRR leads by 5.5~pp under \Rimg,
through retention (99.7\% against 93.6\%), and by 82.7~pp under \Rref. On the common subset, PRR also leads Imprint by
30.5~pp [23.4, 37.5] under \Rimg and 31.2~pp [25.0, 37.5] under \Rref
(Holm-adjusted $p<0.01$), and SI by 81.2~pp [76.6, 85.9] under both.

\begin{figure*}[t]
\centering
\includegraphics[width=\textwidth]{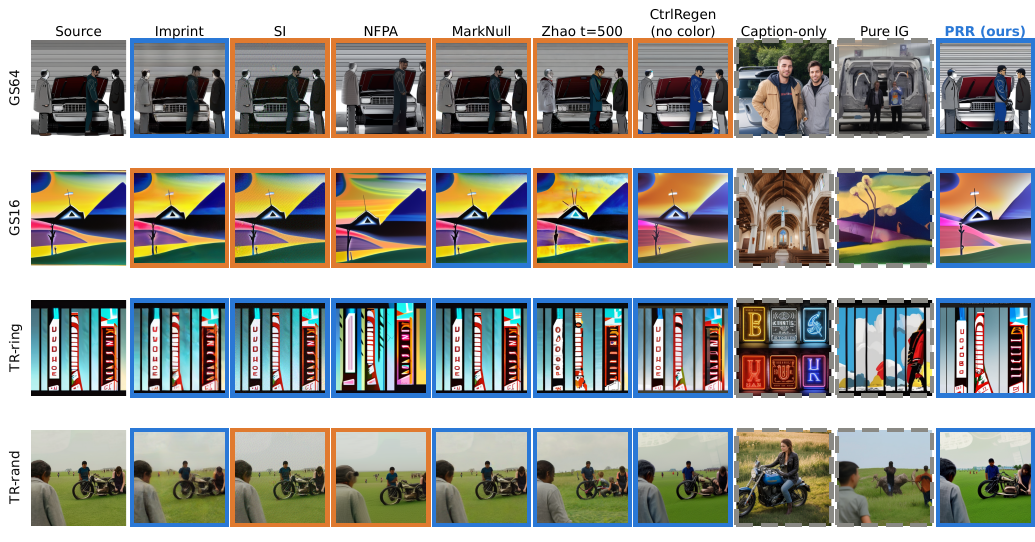}
\caption{The attacks of \cref{tab:common} (Zhao at $t=500$) on four
sources, one per watermark: the first common-subset prompt cluster in
identifier order not used in \cref{fig:teaser}. Frames give the outcome at
the shared calibrated cutoffs: solid blue, retained and undetected under
\Rimg and \Rref; orange, retained but detected under \Rimg or \Rref; dashed
gray, subject not retained. CtrlRegen is without color transfer.}
\label{fig:qualitative}
\end{figure*}

The latent-only attacks follow the budget trade-off of \cref{fig:capacity}:
Zhao keeps the subject but is mostly detected, and Pure IG evades the
tested recovery procedures but loses the subject. Caption-only regeneration, with a caption in
place of DINO features, is never detected but keeps the subject in 34.1\% of
outputs. MarkNull barely changes the image (LPIPS 0.058) but
is detected under \Rimg in 67.0\% of outputs. Regenerating from
fresh noise, PRR redraws the pixels (LPIPS 0.471) and keeps a CLIP similarity
of 0.868 to the source, against 0.636 for caption-only. \Cref{fig:qualitative} shows the attacks of \cref{tab:common} on four sources
chosen by a fixed rule, including the failures.

\begin{figure}[tb]
\centering
\includegraphics[width=\columnwidth]{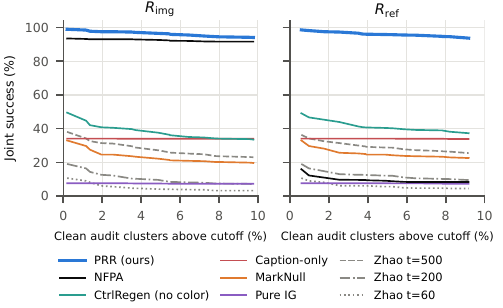}
\caption{Joint success (retained and not detected) of the attacks of
\cref{tab:main}, 1,024 outputs each, under \Rimg (left) and the
reference-assisted \Rref (right). The leftmost point is the calibrated cutoff
of \cref{tab:main}, the largest of 128 clean cluster maxima per corpus; each
next point uses the next-largest.}
\label{fig:cutoff}
\end{figure}

\subsection{Pathway ablation}
\label{sec:exp-ablation}

\begin{table}[t]
\centering
\footnotesize
\setlength{\tabcolsep}{2.6pt}
\begin{tabular}{@{}lrrrrrr@{}}
\toprule
& Non-rec.$\uparrow$ & & \multicolumn{2}{c}{Joint$\uparrow$} & & \\
\cmidrule(lr){2-2}\cmidrule(lr){4-5}
Open pathways & \Rimg & Subj.$\uparrow$ & \Jimg & \Jref & LPIPS$\downarrow$ & CLIP$\uparrow$ \\
\midrule
None (DINO-off)        & 100.0 & 0.0   & 0.0  & 0.0  & .826 & .363 \\
Caption$^\S$           & 100.0 & 34.1  & 34.1 & 34.1 & .800 & .636 \\
DINO (PRR)             & 99.3  & 99.7  & \textbf{99.0} & \textbf{98.6} & .471 & .868 \\
DINO + color           & 99.1  & 99.8  & 98.9 & \textbf{98.6} & .468 & .867 \\
DINO + Canny           & 49.5  & 100.0 & 49.5 & 49.1 & .292 & .907 \\
DINO + Canny + color   & 51.9  & 100.0 & 51.9 & 51.5 & .284 & .909 \\
\bottomrule
\end{tabular}
\caption{Pathways within the CtrlRegen backend, all 128 clusters (1,024
outputs per arm), percentages at the shared calibrated cutoffs. Rows add
source information top to bottom; all arms start from the same
source-independent latents. Non-rec.: no \Rimg test detects the output;
Subj.: subject retained by both review passes; Joint: both. The last row is
CtrlRegen's full configuration, the one above it the CtrlRegen baseline of
\cref{tab:main}. Bold: highest joint success. $^\S$Second review set; other
rows use the first.}
\label{tab:ablation}
\end{table}

The ablation tests the principle's predictions (\cref{tab:ablation}). Its
rows add source information from top to bottom, and retention and recovery
rise together: with no conditioning pathway no subject survives, a caption
keeps 34.1\%, DINO features keep 99.7\% while non-recovery stays at 99.3\%,
and Canny edges keep every subject but let half the outputs be detected,
while color transfer, which carries only global statistics, changes
retention and recovery by at most 2.4~pp.

\subsection{Robustness and cost}
\label{sec:exp-cutoff}

\paragraph{Cutoff.}
\Cref{fig:cutoff} rescores the same
evidence and labels at 16 cutoffs, up to 9.8\% of clean audit
clusters detected. PRR has the highest joint success at every cutoff under
both regimes, from 99.0\% to 94.1\% under \Rimg and from 98.6\% to 93.8\%
under \Rref, where NFPA stays at or below 15.9\%. On the common subset, PRR also stays ahead
of Imprint and SI at every cutoff (supplementary material).

\paragraph{RingID.}
PRR has the highest \Rref joint success of all attacks on RingID
(\cref{tab:main}), and on the common RingID sources it also leads Imprint
and SI (supplementary material).

\paragraph{Cost.}
Per output on one NVIDIA L40, PRR takes 1.88~s, against 0.65~s for NFPA,
13.7~s for MarkNull, 1,083~s for Imprint and 1,244~s for SI.

\section{Limitations and Broader Impact}
\label{sec:limits}

\paragraph{Scope.}
All results use one target model, SDXL at a non-native $512\times512$, three
latent-noise schemes and one semantic encoder. The PRR claims cover Gaussian
Shading and Tree-Ring. On RingID, PRR succeeds jointly on 73.0\% (\Rimg) and
70.3\% (\Rref) of outputs, and NFPA is higher under \Rimg (\cref{tab:main}). Verifiers beyond our test set, for
example with exact inversion~\cite{hong2024exact}, are not evaluated. The
Imprint result concerns its published objective.

\paragraph{Calibration and labels.}
Subject
labels come from automated reviewers, not human raters, and
measure semantic retention, not fidelity. PRR redraws layout and detail
(LPIPS 0.471; 0.06--0.29 for attacks keeping a pixel or latent pathway, 0.60
for NFPA), so it suits uses that need the content, not the exact appearance. The two review passes agree on 97.0--99.2\%
of pairs, and two review sets agree on 99.6\% of PRR outputs (supplementary
material).

\paragraph{Broader impact.}
PRR could be misused to evade watermark verification but uses only public
components. Sign flipping and alignment are cheap countermeasures, and
watermarks should carry key information that survives semantic regeneration.
Code will be released on acceptance.

\section{Conclusion}
\label{sec:conclusion}

Passing the native test is not removal: cheap recovery tests re-detect many
Imprint and NFPA outputs. By limiting what each pathway carries, PRR keeps
the subject and evades these tests on Gaussian Shading and Tree-Ring. Evaluations should report recovery under a
stated verifier.

{
    \small
    \bibliographystyle{ieeenat_fullname}
    \bibliography{main}
}

\clearpage
\setcounter{page}{1}
\maketitlesupplementary

\section{Proofs}
\label{sec:proofs}

\paragraph{Setting.}
$W\in\{0,1\}$ indicates whether the source $X$ is watermarked. $S$ is the
verifier's side information (Tree-Ring: the key; Gaussian Shading: key, nonce
and payload), and $\Pi$ collects the prompt and other fixed conditions. Clean
images receive the same reference side information as their watermarked
counterparts, so $W\perp(S,\Pi)$. PRR produces $Y=G(F,\Pi,U)$ with $F=f(X)$ and
fresh randomness $U$ independent of $(W,S,\Pi,X)$, and no other
source-dependent input reaches $G$. For fixed $(s,\pi)$ and $V\in\{F,Y\}$ write
$P^V_{w}=\mathcal{L}(V\mid W=w,S=s,\Pi=\pi)$. A verifier is a map
$\varphi_s\colon\mathcal{Y}\to\{0,1\}$; its acceptance rates are
$\alpha=P^Y_0(\varphi_s=1)$ and $\beta=P^Y_1(\varphi_s=1)$, and
$D=D_{\mathrm{KL}}(P^F_1\Vert P^F_0)$. All logarithms are natural.

\begin{proposition}[Conditional data processing; \cref{prop:dpi} of the paper]
$I(W;Y\mid S,\Pi)\le I(W;F\mid S,\Pi)$ and
$\lvert\beta-\alpha\rvert\le\min\{\sqrt{D/2},\sqrt{1-e^{-D}}\}$.
\end{proposition}

\begin{proof}
Fix $(s,\pi)$. Given $(S,\Pi)=(s,\pi)$, $Y$ depends on $X$ only through $F$, and
$U$ is independent of $(W,X)$, so $W\to F\to Y$ is a Markov chain and both
classes reach $Y$ through the same kernel $K(\cdot\mid F)=\mathcal{L}(G(F,\pi,U))$.
For the information inequality,
\begin{align}
I(W;Y\mid S{=}s,\Pi{=}\pi)
&\le I(W;F\mid S{=}s,\Pi{=}\pi)
\tag*{\footnotesize data processing, $W\to F\to Y$}
\end{align}
and averaging over $(s,\pi)$ gives the first claim. For the acceptance gap,
\begin{align}
\lvert\beta-\alpha\rvert
&=\bigl\lvert P^Y_1(\varphi_s{=}1)-P^Y_0(\varphi_s{=}1)\bigr\rvert
\tag*{\footnotesize definition of $\alpha,\beta$}\\
&\le \mathrm{TV}(P^Y_1,P^Y_0)
\tag*{\footnotesize total variation (TV) is a sup over events}\\
&\le \mathrm{TV}(P^F_1,P^F_0)
\tag*{\footnotesize same kernel $K$ for both classes}\\
&\le \sqrt{D/2}
\tag*{\footnotesize Pinsker~\cite{canonne2022short}}
\end{align}
Replacing the last step by the Bretagnolle--Huber inequality,
$\mathrm{TV}(P,Q)\le\sqrt{1-e^{-D_{\mathrm{KL}}(P\Vert Q)}}$~\cite{canonne2022short},
gives the second term of the minimum.
\end{proof}

\begin{proposition}[Marginal indistinguishability does not imply conditional indistinguishability]
\label{prop:marginal}
If $W\perp S$, then $I(W;F\mid S)-I(W;F)=I(W;S\mid F)\ge0$. The
difference can approach its maximum $H(W)=\log2$ while $I(W;F)=0$, and the
per-key divergence $D_{\mathrm{KL}}(P^F_1\Vert P^F_0)$ can be arbitrarily
large.
\end{proposition}

\begin{proof}
For the identity,
\begin{align}
I(W;F,S)&=I(W;S)+I(W;F\mid S) \tag*{\footnotesize chain rule, $S$ first}\\
I(W;F,S)&=I(W;F)+I(W;S\mid F) \tag*{\footnotesize chain rule, $F$ first}\\
I(W;S)&=0 \tag*{\footnotesize $W\perp S$}\\
I(W;F\mid S)-I(W;F)&=I(W;S\mid F) \tag*{\footnotesize subtract}\\
&\ge0 \tag*{\footnotesize mutual information (MI) is nonnegative}
\end{align}
For the construction, let $S$ be uniform on $\{1,\dots,N\}$ and independent
of $W\sim\mathrm{Bern}(1/2)$, with $F\mid(W{=}0,S{=}s)$ uniform on
$\{1,\dots,N\}$ and $F=s$ when $W=1$. Then
\begin{align}
\mathcal{L}(F\mid W{=}1)&=\mathrm{Unif}\{1,\dots,N\} \tag*{\footnotesize $S$ uniform}\\
&=\mathcal{L}(F\mid W{=}0) \tag*{\footnotesize construction}\\
I(W;F)&=0 \tag*{\footnotesize equal class laws}
\end{align}
so every score of $F$ alone has an area under the receiver operating characteristic (ROC) curve (AUC) of $0.5$.
With the key, the test $\mathbf{1}\{F=s\}$ accepts with probability $1$ when
$W=1$ and $1/N$ when $W=0$. For every $s$,
\begin{align}
D_{\mathrm{KL}}(P^F_1\Vert P^F_0)
&=\textstyle\sum_f P^F_1(f)\log\frac{P^F_1(f)}{P^F_0(f)}
\tag*{\footnotesize definition}\\
&=1\cdot\log\frac{1}{1/N}
\tag*{\footnotesize $P^F_1$ is a point mass at $s$}\\
&=\log N
\tag*{\footnotesize unbounded in $N$}
\end{align}
and, given $F$, the key decides $W$ up to the event $F=s$ under $W=0$, so
\begin{align}
I(W;S\mid F)
&=H(W\mid F)-H(W\mid F,S)
\tag*{\footnotesize definition}\\
&=\log2-H(W\mid F,S)
\tag*{\footnotesize $I(W;F)=0$}\\
&\to\log2
\tag*{\footnotesize $P(W{=}0\mid F{=}S)=\tfrac1{N+1}\to0$}
\end{align}
as $N\to\infty$.
\end{proof}

\begin{proposition}[Verifier-identity correspondence]
\label{prop:identity}
Among watermarked sources, fix $\Pi=\pi$. Let $P_\pi$ be the joint law of $(S,Y)$
and $Q_\pi$ the product of its marginals, so that $Q_\pi$ replaces the verifier
identity independently while keeping the output law. For one image-only
verifier, let $p_\pi$ and $q_\pi$ be its acceptance rates under $P_\pi$ and $Q_\pi$.
Then $d_{\mathrm{Ber}}(p_\pi\Vert q_\pi)\le I(S;F\mid \Pi{=}\pi,W{=}1)$.
\end{proposition}

\begin{proof}
With $d_{\mathrm{Ber}}(p\Vert q)=p\log\frac pq+(1-p)\log\frac{1-p}{1-q}$,
\begin{align}
d_{\mathrm{Ber}}(p_\pi\Vert q_\pi)
&\le D_{\mathrm{KL}}(P_\pi\Vert Q_\pi)
\tag*{\footnotesize data processing via $\varphi$}\\
&=I(S;Y\mid \Pi{=}\pi,W{=}1)
\tag*{\footnotesize MI is KL to the product}\\
&\le I(S;F\mid \Pi{=}\pi,W{=}1)
\tag*{\footnotesize data processing, $S\to F\to Y$}
\end{align}
\end{proof}

Two checks estimate $p_\pi$ and $q_\pi$: the audit rows of \cref{tab:scheme}
test each output with its own key and one partner-cluster key, and
\cref{tab:identity} tests it with 32 independent identities. A positive gap $p_\pi-q_\pi$ supports
key information in the features; empirical rates are not a lower confidence
bound on the mutual information. Under \Rref the verifier also uses $X$, so
neither \cref{prop:dpi} nor \cref{prop:identity} applies.

\section{Calibration and audit}
\label{sec:supp-calibration}

Calibration uses 128 clean prompt clusters per corpus, disjoint from the 128
evaluation clusters and from the 64 audit clusters per corpus; no normalized
or near-duplicate prompt crosses splits. Each clean source passes through the
12 calibrated attack configurations at seeds 0 and 1 and through the identity
endpoint, and every output is scored against every key of its cluster with
the full test set. \Cref{tab:audit} gives the audit counts. Per-test levels
would not suffice: at the usual levels ($10^{-6}$ for Gaussian Shading,
$0.01$ for Tree-Ring), clean images passed through the attacks are detected
in 15.9\% (calibration split) and 16.5\% (audit split) of \Rref evaluations
for the random Tree-Ring variant.

\begin{table}[h]
\centering
\small
\begin{tabular}{@{}lrrr@{}}
\toprule
Watermark & Cutoff & Detected / 128 & 95\% upper (\%) \\
\midrule
TR-ring & 9.6  & 0 / 0 & 5.6 / 5.6 \\
GS64    & 11.3 & 1 / 1 & 7.0 / 7.0 \\
GS16    & 12.2 & 0 / 0 & 5.6 / 5.6 \\
TR-rand & 14.7 & 0 / 2 & 5.6 / 8.2 \\
RingID  & 15.4 & 0 / 1 & 5.6 / 7.0 \\
\bottomrule
\end{tabular}
\caption{Shared cutoffs (log-evidence, equal for \Rimg and \Rref) and the
audit on 64 clean clusters per corpus, given as \Rimg / \Rref. Upper bounds
average simultaneous one-sided Clopper--Pearson bounds~\cite{clopper1934use} of the two corpora.}
\label{tab:audit}
\end{table}

\section{Detections per scheme}
\label{sec:supp-scheme}

\begin{table}[t]
\centering
\small
\setlength{\tabcolsep}{2.6pt}
\begin{tabular}{@{}llrrrrr@{}}
\toprule
\multicolumn{2}{@{}l}{Detected$\downarrow$} & GS64 & GS16 & TR-ring & TR-rand & RingID \\
\midrule
\multirow{2}{*}{\Rimg} & DINO-off & 0 & 0 & 0 & 0 & 0 \\
                       & PRR      & 0 & 0 & 0 & 7 & 69 \\
\multirow{3}{*}{\Rref} & DINO-off & 0 & 0 & 0 & 0 & 0 \\
                       & PRR      & 1 & 0 & 1 & 9 & 76 \\
                       & NFPA     & 256 & 253 & 101 & 240 & 255 \\
\midrule
\multirow{2}{*}{Audit} & true key  & 0 & 0 & 0 & 6 & 66 \\
                              & wrong key & 0 & 0 & 0 & 0 & 6 \\
\bottomrule
\end{tabular}
\caption{Detected outputs per watermark (lower is better for the
attack, unlike the non-detection counts of \cref{tab:common} of the paper), of 256 per
cell, at the shared calibrated cutoffs. Top: all 128 evaluation clusters
$\times$ 2 seeds. Bottom (audit, \Rimg): PRR applied to watermarked versions
of the 128 audit clusters of \cref{sec:supp-calibration} at 2 seeds, each
output tested with its own key and with the key of a partner audit cluster;
the same regeneration of the clean audit images is detected 0 times.}
\label{tab:scheme}
\end{table}

\Cref{tab:scheme} breaks detections down by scheme. PRR is detected in at
most one of 512 Gaussian Shading outputs and one of 256 TR-ring outputs, and
DINO-off, which carries no source information, is never detected. The audit
rows check that the remaining detections follow the key, consistent with key
information carried by the features (\cref{prop:identity}), and no
clean regeneration is accepted.

\section{Common subset}
\label{sec:supp-common}

On the 128 common-subset outputs (\cref{tab:common} of the paper), alignment
detects NFPA in 32 of 32 GS64, 32 of 32 GS16, 12 of 32 TR-ring and 30 of 32
TR-rand outputs, 106 in total. Before the sign flip, Imprint's Gaussian
Shading outputs decode with mean bit accuracies of 0.34 (GS64) and 0.41
(GS16) over 32 outputs each, below the 0.5 of an unrelated image. On the 32
common RingID sources (seed 0), PRR succeeds jointly on 24 (\Rimg) and 23
(\Rref), Imprint on 20 and 20, and SI on none; the SI and Imprint labels come
from the third review set.
\Cref{tab:commoncutoff} repeats the cutoff analysis of the paper on this
subset, where SI and Imprint were run.

\begin{table}[h]
\centering
\footnotesize
\setlength{\tabcolsep}{3pt}
\begin{tabular}{@{}rrrrrrrrr@{}}
\toprule
& \multicolumn{2}{c}{Audit above (\%)} & \multicolumn{2}{c}{PRR} & \multicolumn{2}{c}{Imprint} & \multicolumn{2}{c}{SI} \\
\cmidrule(lr){2-3}\cmidrule(lr){4-5}\cmidrule(lr){6-7}\cmidrule(lr){8-9}
Rank & \Rimg & \Rref & \Jimg & \Jref & \Jimg & \Jref & \Jimg & \Jref \\
\midrule
 1 & 0.2 & 0.6 & \textbf{125} & \textbf{125} & 86 & 85 & 21 & 21 \\
 2 & 1.2 & 1.0 & \textbf{125} & \textbf{125} & 75 & 83 & 19 & 19 \\
 3 & 1.4 & 1.8 & \textbf{124} & \textbf{124} & 74 & 81 & 18 & 18 \\
 4 & 2.0 & 2.5 & \textbf{124} & \textbf{123} & 74 & 81 & 16 & 16 \\
 5 & 2.5 & 3.5 & \textbf{124} & \textbf{122} & 74 & 77 & 16 & 16 \\
 6 & 3.5 & 3.7 & \textbf{124} & \textbf{122} & 73 & 75 & 10 & 16 \\
 7 & 3.7 & 3.9 & \textbf{124} & \textbf{121} & 73 & 74 & 10 & 16 \\
 8 & 4.9 & 3.9 & \textbf{123} & \textbf{121} & 71 & 74 &  9 & 16 \\
 9 & 5.5 & 4.9 & \textbf{122} & \textbf{119} & 69 & 73 &  9 & 16 \\
10 & 5.5 & 5.3 & \textbf{121} & \textbf{119} & 68 & 73 &  9 & 15 \\
11 & 6.4 & 5.9 & \textbf{120} & \textbf{119} & 68 & 72 &  9 & 13 \\
12 & 7.2 & 6.4 & \textbf{119} & \textbf{119} & 68 & 72 &  9 & 11 \\
13 & 7.8 & 7.8 & \textbf{118} & \textbf{117} & 67 & 70 &  8 & 11 \\
14 & 8.0 & 7.8 & \textbf{118} & \textbf{117} & 67 & 70 &  8 & 10 \\
15 & 9.6 & 8.2 & \textbf{117} & \textbf{117} & 66 & 70 &  7 & 10 \\
16 & 9.8 & 9.2 & \textbf{117} & \textbf{116} & 66 & 68 &  7 & 10 \\
\bottomrule
\end{tabular}
\caption{Joint success (retained and not detected) on the common subset, of
128 outputs per attack (32 prompt clusters $\times$ 4 watermarks, seed 0), at
16 cutoffs. Rank 1 is the shared calibrated cutoff, the largest of 128 clean
cluster maxima per corpus, and gives the counts of \cref{tab:common} of the
paper; rank $r$ uses the $r$-th largest. Audit above: share of clean
held-out audit clusters above the cutoff. The regimes have separate cutoff
ladders, so \Jref can exceed \Jimg. Bold marks the highest joint count.}
\label{tab:commoncutoff}
\end{table}

\section{What the DINO features carry}
\label{sec:supp-features}

\Cref{prop:dpi} bounds an image-only verifier by the watermark information in
$F=f(x)$. Two checks estimate that information from below. They use a
further set of prompt clusters, disjoint from the evaluation clusters and run
with the same target model and PRR settings: 128 watermarked and 512 clean
clusters per watermark, PRR and its DINO-off control, two seeds.

\paragraph{Presence probe.}
The probe sees $F$ but no key: the class token and mean patch token of
DINOv2-giant's penultimate layer (3,072 dimensions), standardized, with
$\ell_2$ logistic regression ($C=0.1$). Each watermark gives
1,024 pairs of a clean and a watermarked source with the same prompt and seed,
from the calibration and audit clusters of that set. Five folds grouped by prompt cluster
give out-of-fold AUCs, with 2,000-draw cluster bootstrap intervals.

\begin{table}[h]
\centering
\small
\begin{tabular}{@{}lccc@{}}
\toprule
Watermark & Probe AUC & Paired acc. & Detector AUC \\
\midrule
GS64    & .48 [.46, .50] & .48 & 1.00 \\
GS16    & .51 [.49, .53] & .52 & 1.00 \\
TR-ring & .57 [.55, .59] & .58 & 1.00 \\
TR-rand & .49 [.46, .51] & .50 & 1.00 \\
\bottomrule
\end{tabular}
\caption{Key-free presence probe on DINO features. Probe AUC: out-of-fold
area under the ROC curve for watermarked against clean sources, 0.5 being
chance, with its 95\% interval. Paired acc.: share of pairs whose watermarked
member scores higher. Detector AUC: the native keyed test on the same kind of
sources, showing that the watermark is present in $x$.}
\label{tab:probe}
\end{table}

\Cref{tab:probe} shows that the features barely separate watermarked from
clean sources without the key (AUC .48--.57), although the keyed detector
separates the sources perfectly. By \cref{prop:marginal}, a key-free probe
cannot exclude per-key information, so the second check uses the key.

\paragraph{Verifier-identity control.}
Each output is tested with its true verifier identity and with 32 independent
wrong ones (Tree-Ring: key; Gaussian Shading: key, nonce and payload), under
all \Rimg tests at the shared cutoffs of \cref{tab:audit}. The gap between
true- and wrong-identity acceptance estimates $p_\pi-q_\pi$ of
\cref{prop:identity}; its interval is a 10,000-draw prompt-cluster bootstrap
stratified by corpus.

\begin{table}[h]
\centering
\footnotesize
\setlength{\tabcolsep}{2.5pt}
\begin{tabular}{@{}llrrrr@{}}
\toprule
& & GS64 & GS16 & TR-ring & TR-rand \\
\midrule
\multirow{3}{*}{PRR} & true / 256      & 1 & 0 & 0 & 8 \\
                     & wrong / 8,192   & 0 & 1 & 1 & 1 \\
                     & gap (pp)        & 0.4 & 0.0 & 0.0 & 3.1 \\
                     &                 & [0.0, 1.2] & [0.0, 0.0] & [0.0, 0.0] & [1.1, 5.5] \\
\midrule
\multirow{3}{*}{DINO-off} & true / 256    & 0 & 0 & 0 & 0 \\
                          & wrong / 8,192 & 0 & 0 & 0 & 1 \\
                          & gap (pp)      & 0.0 & 0.0 & 0.0 & 0.0 \\
                          &               & [0.0, 0.0] & [0.0, 0.0] & [0.0, 0.0] & [0.0, 0.0] \\
\midrule
\multirow{2}{*}{Source} & true / 128     & 128 & 128 & 124 & 128 \\
                        & wrong / 4,096  & 0 & 0 & 249 & 0 \\
\bottomrule
\end{tabular}
\caption{Verifier-identity control under \Rimg at the shared cutoffs: counts
of accepted outputs under the true identity and under 32 wrong identities per
output, and the gap in acceptance rates (true minus wrong) with its 95\%
interval. Source: the native test on the watermarked sources themselves,
a positive control. On the 512 clean audit clusters, PRR outputs are
accepted under their true identity at most once per watermark (of 1,024).}
\label{tab:identity}
\end{table}

In \cref{tab:identity}, true-identity acceptance of PRR outputs stays within
3.1~pp of wrong-identity acceptance for every watermark, and DINO-off shows
no gap.

\section{Subject review}
\label{sec:supp-review}

Reviewers see an anonymous source--output pair, with methods mixed and
ordered at random, and never see a method name or detector result. An output
is \emph{retained} when the main person or object is recognizably the same
and the main scene or event is not replaced; texture, lighting, color tone,
non-essential background and small shape changes are allowed. It is
\emph{lost} when the subject disappears, is replaced, or is deformed beyond
recognition, or when the core action changes. Otherwise it is
\emph{uncertain}. Counts, layout, text and identity are recorded as flags that
affect the label only when they change the core meaning. An output is
retained in our tables only when both passes say retained.

Reviewers are Codex (GPT-6.1-sol) agents, each starting from a fresh context
with the rubric above and one or two batches of boards of eight pairs, with
full-resolution images available on request. No reviewer saw the other pass,
and no execution served both passes. The labels are automated judgements, not
human ratings.

Three review sets cover the outputs: one for the attacks of the main
comparison, one for caption-only, Zhao and the RingID outputs of the other
attacks, and a third for the RingID outputs of SI and Imprint. PRR outputs are
labelled in the first two, so every comparison takes both arms from one set.
The two passes agree on 99.2\% of pairs in the first set and 97.0\% in the
second. The first two sets agree on 99.6\% of PRR outputs; Cohen's
$\kappa$~\cite{cohen1960coefficient} between them is 0.50, because nearly all
PRR outputs are retained.

\end{document}